%% file: main.tex
\documentclass[12pt]{article}

\usepackage[utf8]{inputenc}
\usepackage[T1]{fontenc}
\usepackage{lmodern}
\usepackage{newunicodechar}
\newunicodechar{√}{\ensuremath{\sqrt{}}}
\usepackage{geometry}
\usepackage[font=small]{caption}
\usepackage[hidelinks]{hyperref}
\usepackage{xurl}
\usepackage{graphicx}
\usepackage{tikz}
\usetikzlibrary{arrows.meta, positioning, calc, fit, backgrounds, shapes.geometric}
\usepackage{amsmath}
\usepackage{authblk}
\usepackage[super,sort&compress]{natbib}
\usepackage{color}
\usepackage{tabularx}
\usepackage{booktabs}
\usepackage{rotating}   %
\usepackage{multirow}
\usepackage{float}
\usepackage{placeins}

\title{Multimodal tactile dataset of 1{,}854 garments \\under motion-controlled robotic sliding}

\author[1]{Takekazu~Kitagishi\thanks{Corresponding author: takekazu.kitagishi@zozo.com}}
\author[2]{Michikuni~Eguchi\thanks{eguchi@mvml.slis.tsukuba.ac.jp}}
\author[3]{Yuichi~Hiroi\thanks{y.hiroi@cluster.mu}}
\author[2]{Takefumi~Hiraki\thanks{hiraki@slis.tsukuba.ac.jp}}

\affil[1]{ZOZO Research, Tokyo, Japan}
\affil[2]{University of Tsukuba, Ibaraki, Japan}
\affil[3]{Cluster Metaverse Lab, Tokyo, Japan}

\date{}

\begin{document}
\maketitle

\begin{abstract}
Friction-induced sound and vibration from stroking a garment are closely related to its tactile properties.
They depend on the fabric and on the speed, direction and force of the stroke.
However, no public dataset records them across diverse commercial garments, which hinders comparison between garments.
Here we present the ZOZO Garment Tactile Dataset, a multimodal tactile dataset of 1{,}854 second-hand commercial garments under motion-controlled robotic sliding.
A robot stroked 2{,}096 garment surfaces under 80 conditions (eight directions, five speeds, two forces), four times each.
The dataset contains frictional sound, triaxial acceleration and normal force from 670{,}720 strokes, with photographs, surface scans and fiber composition.
A frictional-sound classifier identified surfaces in held-out repeats with 98.1\% accuracy, indicating that recordings are repeatable and distinguish surfaces.
Accuracy fell to 49.3--86.2\% when both directions along one sliding line were withheld, indicating that recordings depend on sliding direction.
The dataset can help develop technologies that analyze and convey tactile properties of clothing, such as remote tactile communication and fabric design.
\end{abstract}

\begin{figure}[!t]
    \centering
    \includegraphics[width=\linewidth]{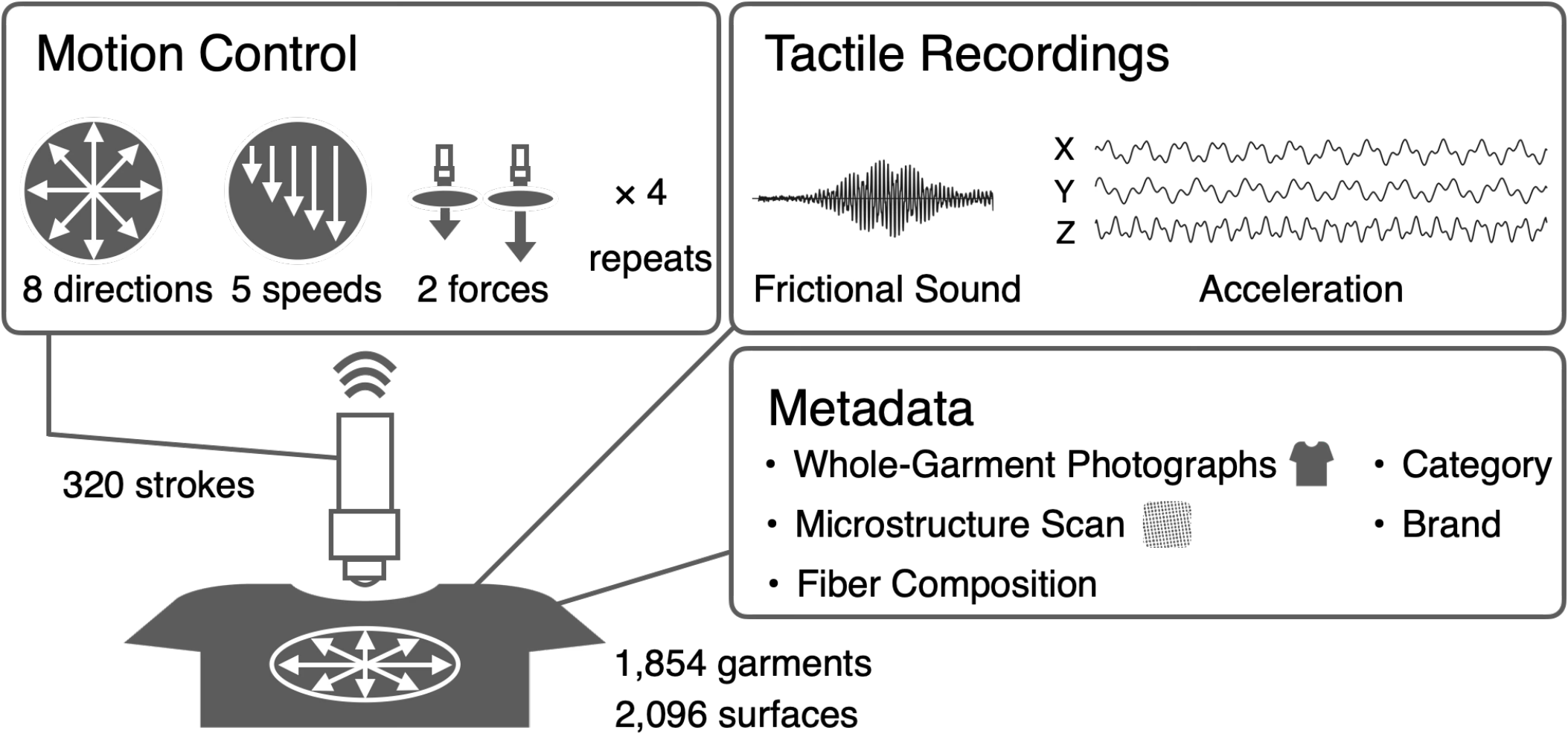}
    \caption{Overview of the ZOZO Garment Tactile Dataset. A robotic arm slides a single sensor head across 2{,}096 measured surfaces of 1{,}854 commercial garments under motion control (bottom left). The commanded contact-condition grid (top left) comprises eight directions $\times$ five sliding speeds (20--60\,mm/s) $\times$ two target normal forces (250 and 500\,mN), with four repeats of every combination. It yields 320 strokes per measured surface and 670{,}720 strokes in total. Each stroke links frictional sound and triaxial acceleration (top right) with measured normal force and the commanded end-effector trajectory. The surface IDs link the time-series records to the images and to metadata describing garment category, brand and fiber composition (bottom right).}
    \label{fig:teaser}
\end{figure}

\section*{Background \& Summary}

Friction and vibration during stroking are important factors in human tactile perception of clothing\cite{Lederman1987-ep,RomaoSantos2023fabric}, and affect the wearer's comfort\cite{Kamalha2013comfort}. Recordings of the frictional sound and vibration during stroking can therefore support technologies that analyze and convey the tactile properties of clothing, such as assessing the surface condition of garments\cite{Cooper2022garment}, designing exploratory actions for robots that examine clothing\cite{Yuan2018-clothing}, and conveying the feel of garment surfaces in e-commerce and virtual reality\cite{10.1145/3586183.3606764,Kitagishi2025pinching,Kitagishi2026pinching}.

This sound and vibration depend on both the fabric and the way it is stroked. On the fabric side, friction against skin depends on the fiber material, the yarn, the surface structure, the fabric construction and the finishing\cite{Derler2012skin}. Fabrics made of natural yarns such as wool and cotton tend to show higher friction than those made of synthetic yarns\cite{Derler2012skin}, and surface hairiness is an important factor in fabric friction\cite{Bueno2013hairy}. Even when fabrics are woven from the same cotton yarn, weave and yarn density affect measured surface roughness\cite{Penko2025geometry}, and the structure of a fabric affects the spectrum of the vibration induced in a finger that slides over it\cite{Fagiani2012finger}. On the stroking side, frictional force differs between the warp and weft directions for some woven fabrics\cite{Ezazshahabi2015friction}, and experiments on surfaces that include fabrics have shown that sliding speed changes the frequency content of fingertip vibrations\cite{Manfredi2014texture}. Recordings accompanied by information on each fabric and on how it was stroked therefore make it possible to examine how friction-induced sound and vibration differ between fabrics, and to convey these differences.

However, the lack of a public dataset that records diverse commercial garments under controlled stroking conditions has hindered the study of how these signals differ between individual garments (Table~\ref{tab:related_datasets}). Datasets recorded under controlled sliding cover material samples rather than garments. The Cluster Haptic Texture Dataset applies the same combinations of sliding direction, speed and normal force (the force pressing the probe against the surface) to 118 surfaces, of which 16 are fabrics\cite{Eguchi2026texture_scidata}. HapTex records friction from 118 fabric specimens stroked by a bare finger within target ranges of speed and normal force\cite{Jiao2019-hd}. Other haptic datasets record vibration and force from diverse materials, of which fabrics form a small part\cite{Culbertson2014-go,Strese2014-ye,balasubramanian2024sens3,devillard2025tactile}. Datasets that cover garments record tactile images during pressing or grasping rather than the signals produced by stroking\cite{Yuan2018-clothing,Luo2018-vitac,wang2025mllmfabric}. Studies that record contact signals during sliding or rubbing cover 7 to 20 fabric specimens\cite{wang2022fabric,andrussow2025fabric}. FabricTouch links participants' forearm motion and muscle activity during garment exploration to their tactile ratings\cite{olugbade2023fabrictouch}. Recordings of sliding contact are therefore available for at most about 120 fabric specimens rather than garments.

Here we present the ZOZO Garment Tactile Dataset (Fig.~\ref{fig:teaser}), a multimodal tactile dataset of 1{,}854 garments under motion-controlled robotic sliding. The garments are second-hand commercial products spanning 11 garment categories, 143 subcategories and 776 brands, and we measured them on 2{,}096 surfaces. Following the recording system and recording design of earlier studies\cite{Eguchi2025clothing,Eguchi2026texture_scidata}, a robotic arm stroked each surface with the same sensor head in eight directions, at five speeds and at two target normal forces, four times each, giving 670{,}720 strokes. Each stroke provides frictional sound, triaxial acceleration and normal force. The dataset also includes whole-garment photographs, surface scans and the product information that accompanies commercial garments, such as fiber composition, category and brand.

We validated the dataset in four experiments. The first assessed the reliability of the measurements by examining how closely repeated strokes on the same surface agreed. The second examined whether the recordings distinguish individual measured surfaces. The third examined how the recordings depend on the stroking motion. The fourth examined how well product attributes can be predicted from the recordings, and how this depends on the number of training surfaces.

The dataset makes three contributions.

\begin{itemize}
    \item \textbf{Multimodal recordings of diverse commercial garments.} The dataset links frictional sound, triaxial acceleration and normal force from sliding strokes to whole-garment photographs, surface scans and product information for second-hand commercial garments from 11 categories and 143 subcategories.
    \item \textbf{Recording under motion-controlled robotic sliding.} Following the recording system and recording design of earlier studies\cite{Eguchi2025clothing,Eguchi2026texture_scidata}, a robotic arm stroked every surface with the same sensor head under the same combinations of direction, speed and target normal force, and repeated each combination, so that users can compare recordings across garments.
    \item \textbf{Technical validation and baseline results.} We report the agreement between repeated strokes, the identification of individual surfaces, the prediction of contact conditions and the prediction of product attributes. These results document the quality of the recordings and serve as baselines for users of the dataset.
\end{itemize}

\begin{table}[!htbp]
\centering
\caption{Haptic datasets relevant to measuring fabrics and garments, ordered by publication year. For mixed-material datasets, the table reports both the fabric count and the total.}
\label{tab:related_datasets}
\small
\setlength{\tabcolsep}{3pt}
\renewcommand{\arraystretch}{1.15}
\begin{tabularx}{\linewidth}{@{}>{\raggedright\arraybackslash}p{.18\linewidth}>{\raggedright\arraybackslash}p{.16\linewidth}>{\raggedright\arraybackslash}p{.17\linewidth}>{\raggedright\arraybackslash}p{.13\linewidth}>{\raggedright\arraybackslash}p{.12\linewidth}>{\raggedright\arraybackslash}X@{}}
\toprule
\textbf{Study (year)} & \textbf{Specimens} & \textbf{Main records} & \textbf{Probe} & \textbf{Contact action} & \textbf{Contact conditions} \\
\midrule
ViTac Cloth\cite{Luo2018-vitac} (2018) & 100 clothing items & Visual and tactile images & Handheld GelSight & Pressing & Pressed normally to the surface \\
Yuan et al.\cite{Yuan2018-clothing} (2018) & 153 clothing and textile items & Tactile images, attribute labels & GelSight gripper & Grasp and squeeze & Robot selects exploration locations \\
HapTex\cite{Jiao2019-hd} (2019) & 118 fabric specimens (120 total) & Friction force, normal force, displacement, speed & Bare finger & Sliding & Prescribed direction and target ranges for speed and normal force \\
Wang et al.\cite{wang2022fabric} (2022) & 7 fabric specimens & Capacitive tactile signals & Sensorized gripper & Sliding while grasping & Up and down, 6 speeds, multiple grasp pressures; some combinations omitted \\
Devillard et al.\cite{devillard2025tactile} (2025) & 2 fabric specimens (10 surfaces total) & Sound, acceleration, force, position, surface images & Bare finger & Free and guided sliding & Guided paths; constant-speed and constant-load trials run separately \\
Andrussow et al.\cite{andrussow2025fabric} (2025) & 20 fabric specimens & Tactile images, sound, joint positions & Soft robotic fingertips & Grasp and rub & Common rubbing motion across specimens \\
MLLM-Fabric\cite{wang2025mllmfabric} (2025) & 220 fabric specimens & Visual and tactile images, normal force & GelSight Mini & Robotic pressing & Two 10\,s presses per specimen \\
Cluster Haptic Texture Dataset\cite{Eguchi2026texture_scidata} (2026) & 16 fabric specimens (118 surfaces total) & Sound, acceleration, normal force, position, surface images & Rubber tip on a 3-axis stage & Straight sliding & 8 directions $\times$ 5 speeds $\times$ 2 normal-force levels $\times$ 2 repeats \\
\midrule
\textbf{This study} & \textbf{1{,}854 garments (2{,}096 measured surfaces)} & Frictional sound, triaxial acceleration, normal force, surface images & Rubber tip on a robot arm & Straight sliding & 8 directions $\times$ 5 speeds $\times$ 2 target normal forces $\times$ 4 repeats \\
\bottomrule
\end{tabularx}
\end{table}

\FloatBarrier

\begin{samepage}
\section*{Methods}

We recorded 2{,}096 surfaces of 1{,}854 commercial garments. A \emph{measured surface} is an area of a garment measured under a single surface ID. On each surface, the rubber tip traveled 90\,mm along a diameter of a measurement circle with a radius of 45\,mm. We used eight sliding directions (0$^\circ$--315$^\circ$ in 45$^\circ$ increments), five commanded speeds (20, 30, 40, 50 and 60\,mm/s), and two target normal forces (250 and 500\,mN). One sliding pass of the rubber tip across a measured surface constitutes one stroke. We recorded each of the 80 conditions four times, yielding 320 strokes per measured surface.
\end{samepage}

\subsection*{Measurement apparatus}

\begin{figure}[!htbp]
    \centering
    \includegraphics[width=0.815\linewidth]{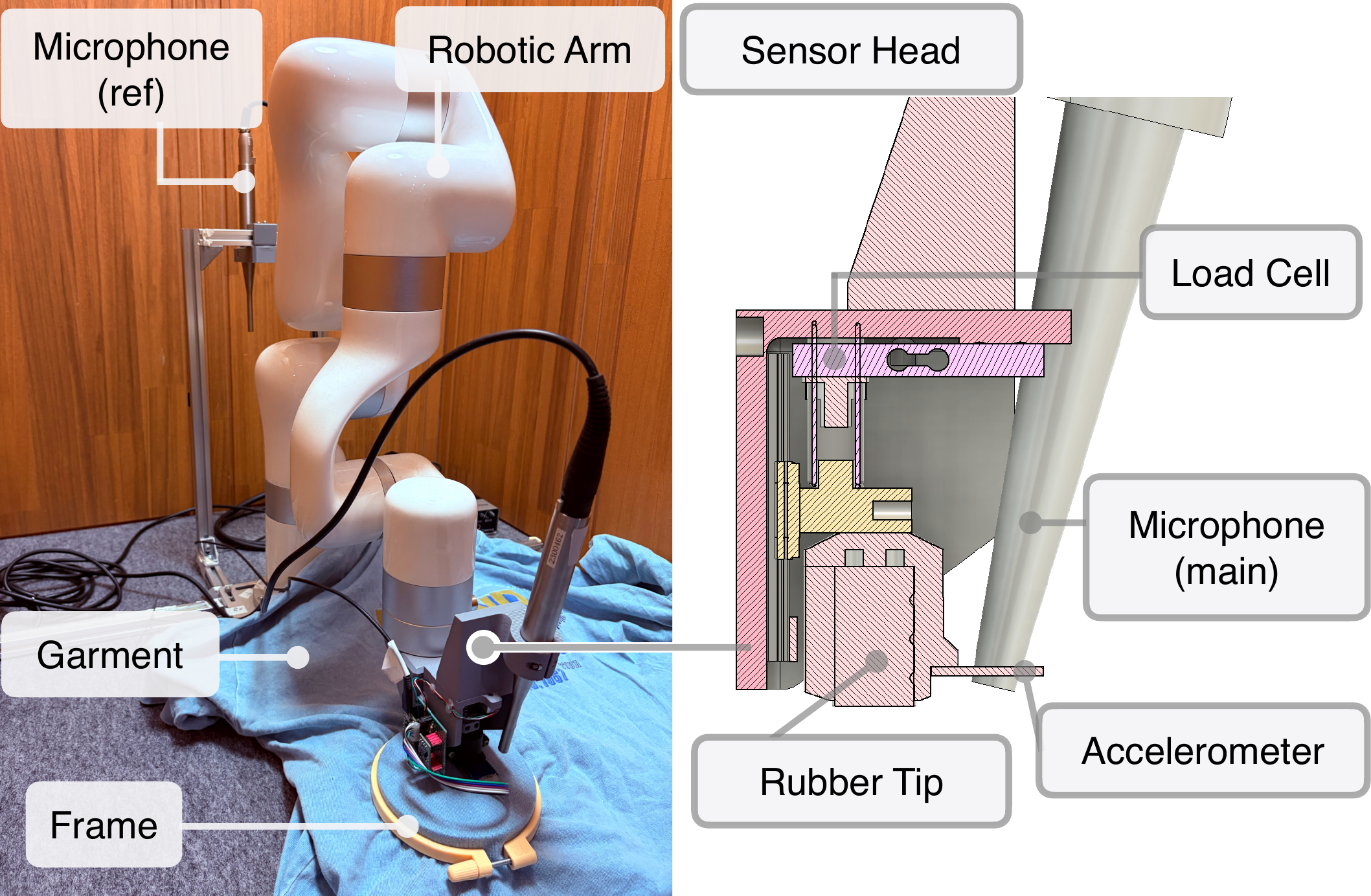}
    \caption{Garment measurement apparatus. A robotic arm moves the sensor head across the surface of a garment secured in a frame. The inset shows a cross-section of the sensor head.}
    \label{fig:system}
\end{figure}

To measure commercial garments without cutting them, we used a measurement system built around a robotic arm. The system consists of a sensor head with a rubber tip, a robotic arm that moves the head, and a fixture that holds the garment flat (Fig.~\ref{fig:system}). An accelerometer attached directly to the rubber tip measured the mechanical vibration transmitted to the tip, while a main microphone near the contact recorded frictional sound radiated into the air. A load cell measured the normal force during sliding. The system did not measure tangential force. We describe the components below.

\paragraph{Robotic arm and rubber tip.}
We controlled a robotic arm (xArm 5 Lite, UFACTORY) from a host PC (ThinkPad X13, Lenovo) through the xArm SDK. Commands specified the stroke start and end points, speed, and contact height used to set the target normal force. The rubber tip was a cylindrical urethane-rubber part (SCXN15-25, MISUMI) of the same type as that used in the Cluster Haptic Texture Dataset\cite{Eguchi2026texture_scidata}, with a diameter of 15\,mm and a hardness of Shore A 15.

\paragraph{Microphones.}
We used two omnidirectional microphones (M30, Earthworks). We attached the main microphone to the sensor head and positioned the reference microphone away from the contact. We recorded the reference signal so that noise from the apparatus and surroundings can be estimated. We connected both microphones to the same USB audio interface (UR22mkII, Steinberg) and recorded them as two channels at 44.1\,kHz.

\paragraph{Load cell.}
A load cell (SC616C-1kg, Sensor and Control) measured the normal force through a spring mechanism, and an A/D converter (HX711, Avia Semiconductor) digitized its output. The load cell itself has a rated capacity of approximately 9.8\,N and a nominal accuracy of 0.05\% of full scale (approximately 0.005\,N)\cite{SensorControlSC616C}.

\paragraph{Accelerometer.}
We attached a triaxial MEMS accelerometer (IIS3DWB, STMicroelectronics) to the rubber tip\cite{STIIS3DWB}. A microcontroller (Teensy 4.1, PJRC) sent acceleration and force data to the host PC over USB serial communication, and the host PC stored them with timestamps.

\paragraph{Fixture and recording environment.}
An adhesive sheet, frame and clips held the garment. We performed the measurements in a soundproof booth installed in a warehouse at ZOZO, Inc., with the ventilation fan switched off during recording.

\paragraph{Firmware and host logging.}
The microcontroller firmware set the accelerometer to a full-scale range of $\pm4\,g$, applied no additional filtering and inverted the sign of the Y axis. In the saved data, the Z axis is vertical and the X and Y axes align with the horizontal axes of the robot. The HX711 output rate was 80 samples/s. The firmware read the HX711 on channel A with a gain of 128, subtracted an offset taken once at start-up, converted the reading to whole grams and then to newtons (0.0098\,N per gram). The saved force values therefore have a resolution of 9.8\,mN. On each loop, the firmware sent the latest acceleration and force values, and the host saved each received frame with its arrival time, without resampling. The saved rows are therefore not uniformly spaced in time.

\subsection*{Garments and measured surfaces}

All garments measured in this study were second-hand commercial garments taken, without selection, from a ZOZO, Inc. warehouse. When the outer fabric and the lining differed in material or in feel, operators recorded both sides, outer side first. The dataset does not include garments too thick to fit the frame, which operators could not measure. Where a product combined parts of different materials, such as sleeves and body, contrast fabric or set items, operators recorded each part under its own identifier (10 operator reports).

Operators followed a procedure manual to register garments and select categories and subcategories from a predefined list. The registration form had fields for the measured side, whole-garment photographs and photographs of composition and other tags.

We acquired close-up color scans separately from the registration form with a flatbed scanner (GT-X830, EPSON), using a 10\,mm $\times$ 10\,mm scan area and a 12{,}800\,dpi scan setting. The scan location is not registered to the sliding area.

\subsection*{Recording procedure}

\begin{enumerate}
    \item \textbf{Selection and mounting.} We selected regions, such as hems, that commonly contact the hands or skin during wear. With the measured surface facing upwards, the operator smoothed out wrinkles, tensioned the fabric flat in the frame, and checked that the robotic arm could move within the sliding area. The operator chose the in-plane orientation of the fabric. Its grain could therefore have different orientations relative to the robot axes across surfaces.
    \item \textbf{Contact height and sliding line.} The program set the contact height commanded to the robot according to the target normal force. The load cell measured the force during sliding, and the program stored it as a time series. Direction labels are clockwise bearings of the stroke start point from the center of the measurement circle in the robot's horizontal coordinate system. A 0$^\circ$ stroke traveled from the $+y$ side to the $-y$ side, and a 90$^\circ$ stroke from the $+x$ side to the $-x$ side.
    \item \textbf{Recording.} The operator closed the door of the soundproof booth, ran the initialization procedure that sets the normal force, started the recording program and checked that it was running normally. The program then executed the 320 strokes in sequence. We numbered the repeats of each condition 0--3.
    \item \textbf{Removing the garment.} After recording, the operator removed the garment and returned it to inventory. The operator repeated the measurements if the fabric had moved during recording.
\end{enumerate}

The program recorded the strokes at 250\,mN before those at 500\,mN, with repeats 0 to 3 in sequence at each force level. Before the strokes at each target normal force, it lowered the rubber tip in 0.05\,mm steps until the load-cell reading reached the target and used that height for the strokes at that force level. The robot held the height during sliding, without force feedback.

\begin{figure}[!tb]
    \centering
    \includegraphics[width=\linewidth]{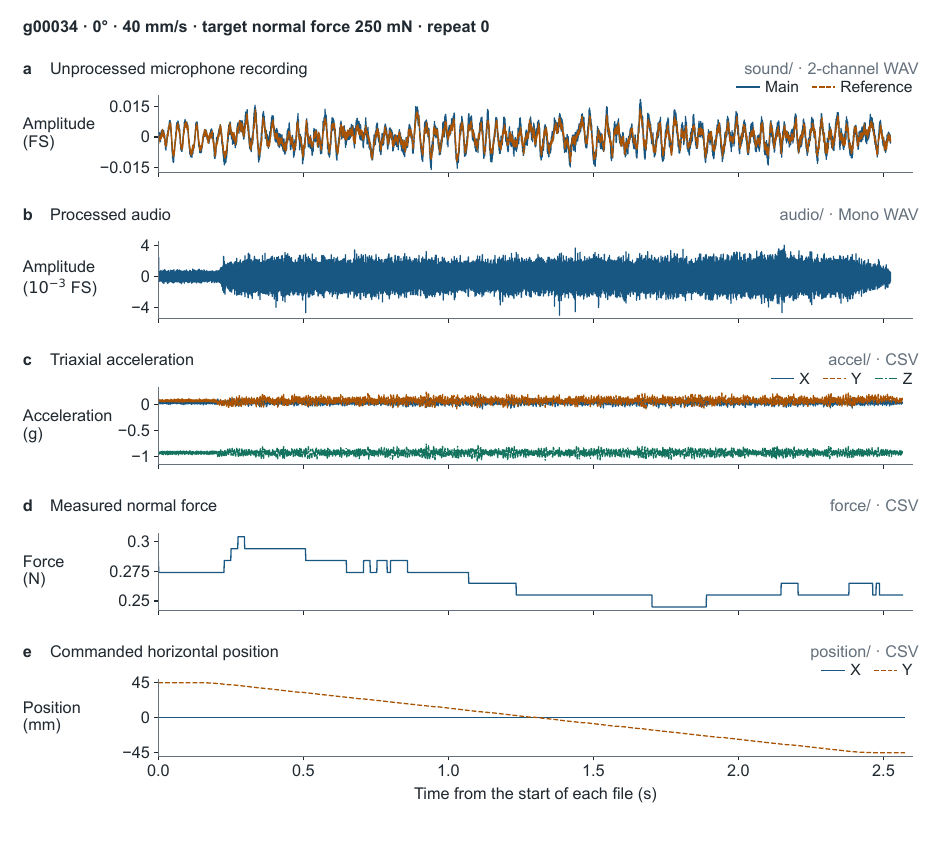}
    \caption{Five streams recorded for one stroke on \texttt{g00034}. The direction was 0$^\circ$, the commanded speed was 40\,mm/s, the target normal force was 250\,mN, and the repeat index was 0. \textbf{a} Unprocessed main- and reference-microphone signals. \textbf{b} Processed audio. \textbf{c} Triaxial acceleration. \textbf{d} Measured normal force. \textbf{e} Commanded horizontal position. Time is measured from the start of each file.}
    \label{fig:stroke_records}
\end{figure}

\subsection*{Signal acquisition and processing}

\subsubsection*{Signal acquisition and timestamp logging}

The acquisition program used separate threads to receive audio, acceleration and force, and robot trajectories. We saved timestamps in the CSV files and commanded trajectories in the horizontal position logs.

\subsubsection*{Audio processing}

After recording, we derived one-channel audio from each two-channel recording with a normalized least mean squares (NLMS) filter that takes the reference-microphone signal as input\cite{Eguchi2026texture_scidata,Widrow1975anc}. For each WAV file, a 700-tap noncausal filter took 350 reference samples up to and including the current sample and 350 future samples, with zero padding at the boundaries, and we subtracted the filter output from the main signal to produce mono audio. The update coefficient was 1.0, the leakage coefficient was 0.001, and the normalization term was the squared norm of the reference vector plus $10^{-6}$. We initialized the filter coefficients for each file from a Gaussian distribution with mean 0 and standard deviation 0.01. We applied no interchannel delay correction, output-amplitude normalization or prewhitening. With these settings, the processed audio closely follows the sample-to-sample difference of the main-microphone signal, so the processing acts mainly as a fixed high-pass filter on the main channel (Experiment I). Figure~\ref{fig:stroke_records}a,b shows the stored signals before and after processing on separate amplitude scales.

\subsection*{Ethics statement}

This study involved mechanical measurements of commercial garments and did not involve human participants, human tissue or animals. The Research Ethics Committee of Cluster, Inc. reviewed and approved the measurement protocol and apparatus (notice no.~2025-008).

\section*{Data Records}
\label{sec:data_records}

The dataset contains records from 2{,}096 measured surfaces of 1{,}854 commercial garments. It occupies 1.62\,TB.

\subsection*{Directory structure and file naming}

Time-series files are stored by stream and measured surface, images by type, and tables that apply to all surfaces in \texttt{metadata/} (Fig.~\ref{fig:structure}). The surface ID \texttt{g\#\#\#\#\#} identifies a measured surface in folder names, in file names and in the \texttt{surface\_id} column of \path{metadata/garment_metadata.csv}.

\begin{figure}[H]
    \centering
    \begin{minipage}{0.92\linewidth}
    \small
\begin{verbatim}
zozo-garment-tactile-dataset/
|-- README.md
|-- LICENSE
|-- sensor_data/
|   |-- audio/g#####/          processed audio (WAV)
|   |-- sound/g#####/          unprocessed two-channel audio (WAV)
|   |-- accel/g#####/          triaxial acceleration (CSV)
|   |-- force/g#####/          measured normal force (CSV)
|   +-- position/g#####/       commanded position (CSV)
|-- images/
|   |-- microstructure/        surface microstructure scans
|   |-- fullbody/              whole-garment photographs
|   |-- brand_tag/             brand tag photographs
|   |-- composition_tag/       composition tag photographs
|   +-- other_tag/             other care tag photographs
|-- metadata/
|   |-- garment_metadata.csv   attributes of each measured surface
|   |-- known_anomalies.csv    recordings with known anomalies
|   |-- anomaly_patterns.csv   definitions of the anomaly codes
|   +-- splits/                training, validation and test IDs
|-- manifests/                 file inventories and checksums
+-- _representative_sample/    example files for 11 surfaces
\end{verbatim}
    \end{minipage}
    \caption{Directory structure of the dataset after extraction. \texttt{g\#\#\#\#\#} denotes a measured surface ID.}
    \label{fig:structure}
\end{figure}

\FloatBarrier

The names of time-series files give the surface ID, direction (degrees), commanded speed (mm/s), target normal force (mN) and repeat index (0--3), in that order, separated by underscores. Direction denotes the bearing of the start point from the center of the measurement circle. For example, \path{g00042_135_40_250_0.wav} contains the frictional sound for repeat 0 on surface \texttt{g00042} at 135$^\circ$, 40\,mm/s and a target force of 250\,mN. Files with the same name in different streams belong to the same stroke.

\subsection*{Time-series files}

\begin{table}[!htbp]
\centering
\small
\caption{Formats and contents of the time-series files for one stroke.}
\label{tab:signals_logged}
\begin{tabularx}{\linewidth}{@{}l l X@{}}
\toprule
\textbf{Directory} & \textbf{Format} & \textbf{Channels or columns} \\
\midrule
\texttt{audio/} & WAV, 44.1\,kHz, 16-bit & One channel: processed audio. \\
\texttt{sound/} & WAV, 44.1\,kHz, 16-bit & Two channels of unprocessed audio. Channel 0 is the main microphone and channel 1 is the reference microphone. \\
\texttt{accel/} & CSV & \texttt{time} (s), triaxial acceleration \texttt{X, Y, Z} (g). Rows are not uniformly spaced (median about 8{,}590 rows/s). \\
\texttt{force/} & CSV & \texttt{time} (s), measured normal force \texttt{force} (N). Saved on the same frames as \texttt{accel/}; values are multiples of 9.8\,mN. \\
\texttt{position/} & CSV & \texttt{time} (s), commanded horizontal position \texttt{X, Y} (mm), at about 96 rows/s. \\
\bottomrule
\end{tabularx}
\end{table}

Each of the five streams holds one file for each of the 670{,}720 strokes (320 per measured surface), giving 3{,}353{,}600 files in total (Table~\ref{tab:signals_logged}; Fig.~\ref{fig:stroke_records}). We derived the \texttt{audio/} files from the \texttt{sound/} files by the processing described in Methods, and changes in the commands in \texttt{position/} mark the interval of commanded sliding.

\subsection*{Image files}

\begin{figure}[!htbp]
    \centering
    \includegraphics[width=\linewidth]{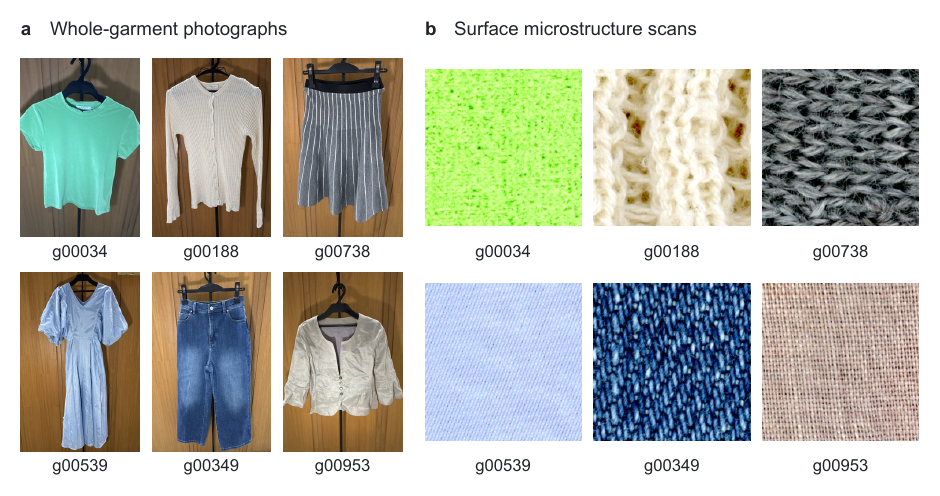}
    \caption{Paired images for six measured surfaces. \textbf{a} Whole-garment photographs. \textbf{b} Surface microstructure scans in the same order. Each photograph and its corresponding scan carry the same public measured-surface ID. Figure~\ref{fig:stroke_records} shows an example stroke for \texttt{g00034}.}
    \label{fig:metadata}
\end{figure}

For each measured surface, \texttt{images/} contains a surface microstructure scan, a whole-garment photograph and any available tag photographs (Fig.~\ref{fig:metadata}). The standard scan covers $10\,\mathrm{mm}\times10\,\mathrm{mm}$ and is stored as a $5{,}039\times5{,}039$-pixel RGB TIFF with 16 bits per channel.

\subsection*{Metadata and supporting files}

The attribute table \path{metadata/garment_metadata.csv} has one row per measured surface (Table~\ref{tab:metadata_columns}).

\input{tables_metadata_columns.tex}

\path{metadata/known_anomalies.csv} lists recordings with known anomalies, and \path{metadata/anomaly_patterns.csv} defines the anomaly types. All files matched the SHA-256 checksums recorded in \texttt{manifests/}.

\FloatBarrier

\subsection*{Composition of the measured surfaces}
\label{sec:data_overview}

\begin{figure}[p]
    \centering
    \includegraphics[height=0.70\textheight]{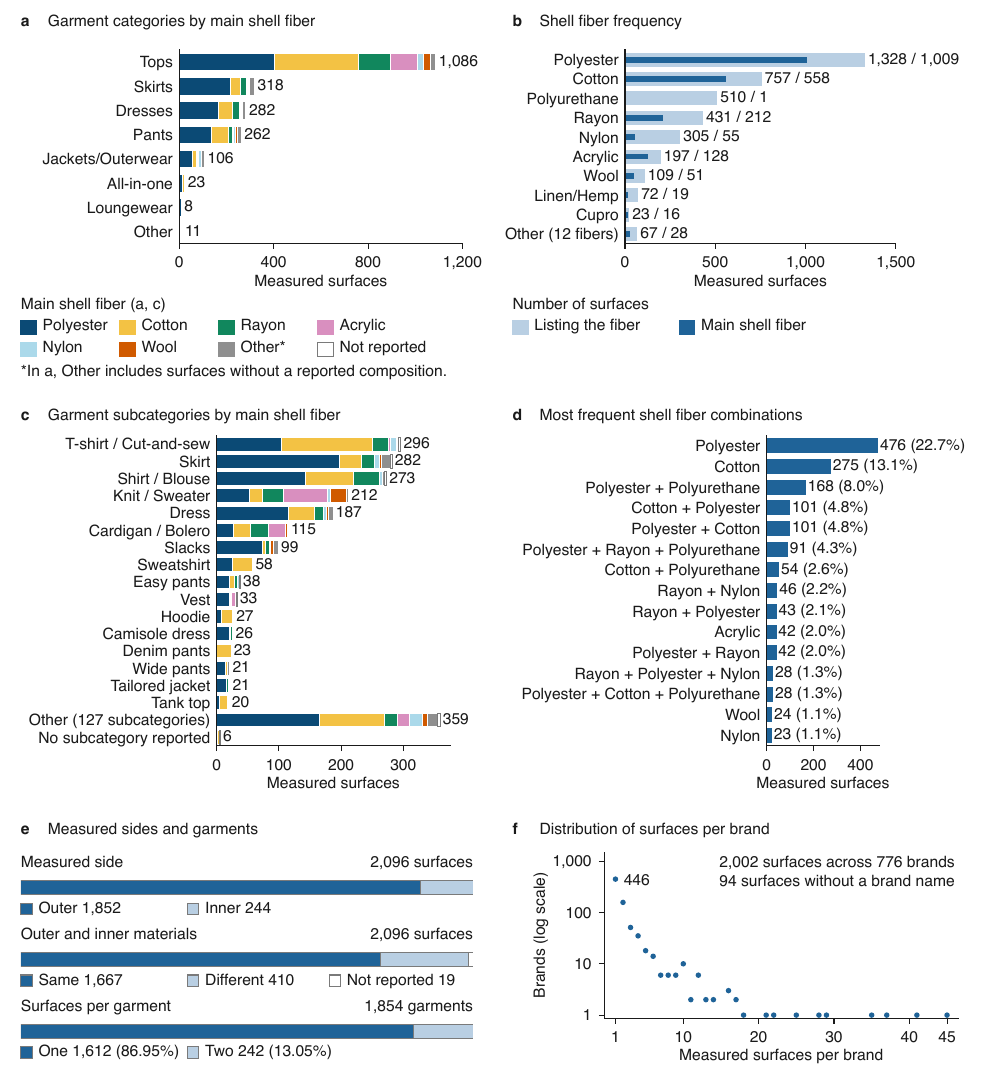}
    \caption{Composition of the 2{,}096 measured surfaces. \textbf{a} Garment categories by main shell fiber. \textbf{b} Surfaces that list each fiber (light) or have it as the main shell fiber (dark). \textbf{c} Subcategories with at least 20 surfaces, by main shell fiber. \textbf{d} The 15 most frequent combinations of shell fibers. \textbf{e} Measured side, whether the outer and inner materials match, and the number of measured surfaces per garment. \textbf{f} Measured surfaces per brand on a logarithmic axis. Surfaces without a reported composition appear in the other category (a) and as open segments (c).}
    \label{fig:demographics}
\end{figure}

Figure~\ref{fig:demographics} shows the distribution of the 2{,}096 measured surfaces across the attributes in the metadata (Table~\ref{tab:metadata_columns}). Figure~\ref{fig:demographics}a shows the distribution across garment categories. Tops are the most common and account for about half of the surfaces (1{,}086). Figure~\ref{fig:demographics}b shows the distribution across shell fibers. Polyester is the most common main shell fiber (1{,}009 surfaces). Among the subcategories in Fig.~\ref{fig:demographics}c, T-shirts and cut-and-sew tops are the most common (296 surfaces). Of the surfaces, 1{,}852 are outer and 244 are inner (Fig.~\ref{fig:demographics}e). One brand contributes 45 surfaces, but 446 of the 776 brands contribute only one (Fig.~\ref{fig:demographics}f).

\FloatBarrier

\section*{Technical Validation}

Technical validation addressed four questions: whether repeated strokes on the same surface agree (Experiment I), whether the recordings distinguish individual surfaces (Experiment II), whether they carry information on the stroking motion (Experiment III) and whether their relation to product information strengthens with the number of training surfaces (Experiment IV).

\subsection*{Setup}

\begin{figure}[H]
    \centering
    \includegraphics[width=\linewidth]{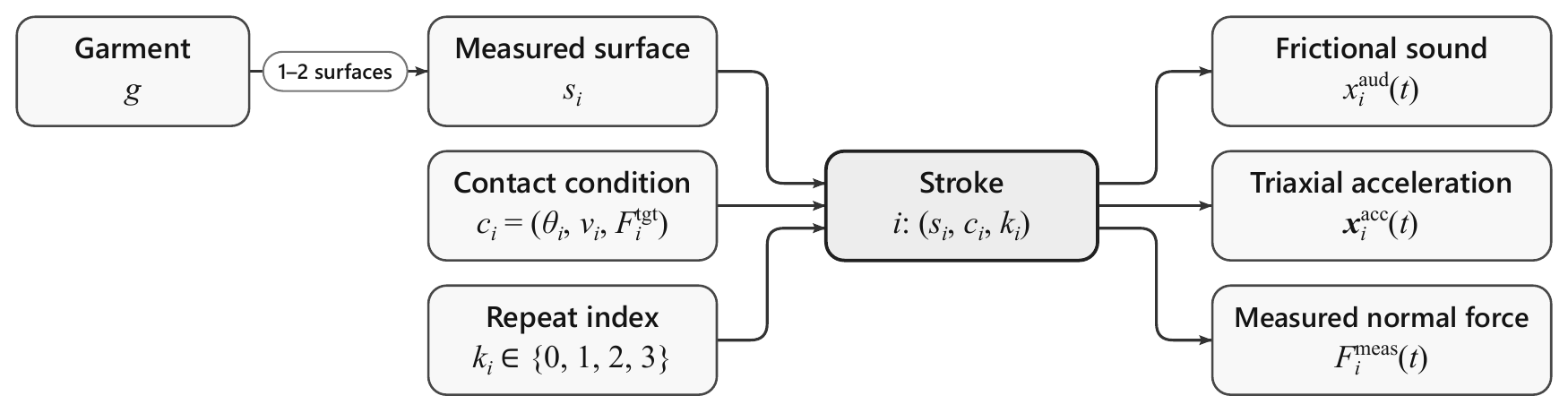}
    \caption{Stroke identifiers and corresponding recordings. The tuple of measured surface $s_i$, contact condition $c_i$, and repeat index $k_i$ identifies stroke $i$. The corresponding time series contain frictional sound $x_i^{\mathrm{aud}}(t)$, triaxial acceleration $\mathbf{x}_i^{\mathrm{acc}}(t)$, and measured normal force $F_i^{\mathrm{meas}}(t)$.}
    \label{fig:stroke_configuration}
\end{figure}

Each stroke is identified by its measured surface, its contact condition and its repeat index, which runs from 0 to 3 (Fig.~\ref{fig:stroke_configuration}). The contact condition consists of the direction label, the commanded speed and the target normal force. The direction label is the bearing of the stroke's starting point relative to the center of the measurement circle.

\paragraph{Signal preprocessing.}
The preprocessing and model design drew on the technical validation of the Cluster Haptic Texture Dataset\cite{Eguchi2026texture_scidata}. We processed the three acceleration axes separately.

All experiments that take audio as input used the processed audio in \texttt{audio/}. We resampled the full recording of each stroke to 22.05\,kHz for frictional sound, 1\,kHz for each acceleration axis, and 5\,kHz for measured normal force.

\begin{figure}[!htbp]
    \centering
    \includegraphics[width=\linewidth]{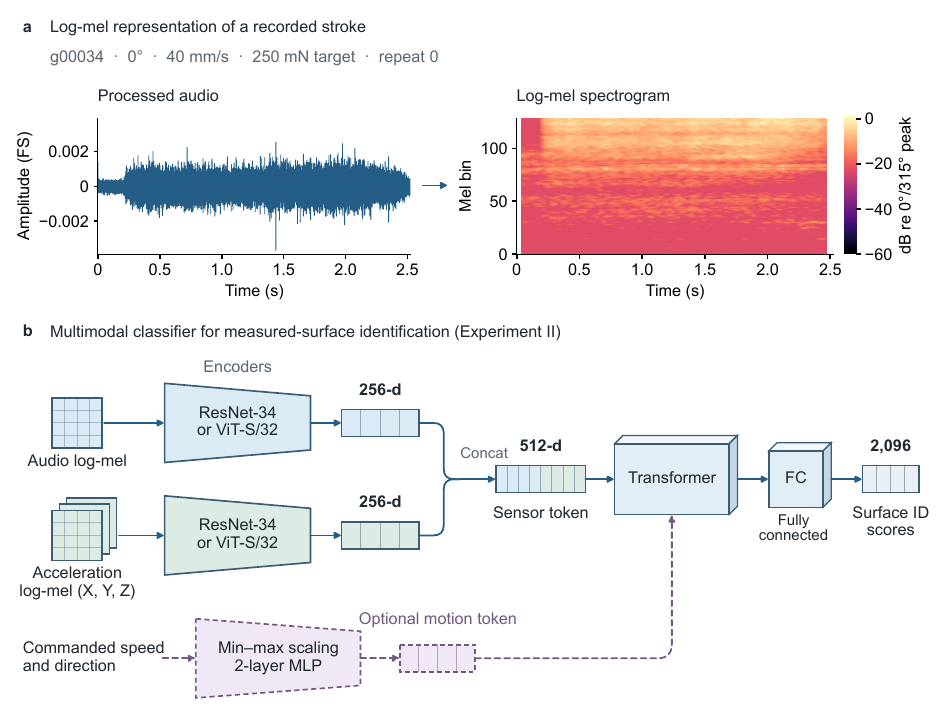}
    \caption{Log-mel representation and multimodal classifier for Experiment II. \textbf{a} Full-length processed audio and its log-mel spectrogram for the 0$^\circ$ stroke in Fig.~\ref{fig:stroke_records}b. The color range is $-60$ to 0\,dB, relative to the maximum mel power across the 0$^\circ$ and 315$^\circ$ recordings with the same surface ID, commanded speed, target force and repeat index. \textbf{b} Separate encoders produce 256-dimensional features for audio and triaxial acceleration. The features are concatenated into a 512-dimensional token and passed through the Transformer and a fully connected layer to score the 2{,}096 measured-surface IDs. The dashed branch supplies an optional token derived from commanded speed and direction.}
    \label{fig:classifier_architecture}
\end{figure}

\paragraph{Log-mel spectrograms.}
We converted each resampled signal to a log-mel spectrogram with 128 mel bands\cite{gong21b_interspeech}. The FFT length and hop length were 2{,}048 and 512 samples for frictional sound, and 512 and 128 samples for each acceleration axis and for measured normal force. We expressed mel-band power in dB relative to its maximum over the full recording, separately for each file and signal. Figure~\ref{fig:classifier_architecture}a illustrates the time--frequency representation on a full recording using the color reference defined in its caption.

In Experiments II--IV, we computed log-mel spectrograms for the full recorded signal of each stroke. For both training and evaluation, we randomly selected a contiguous segment of approximately one second within the full recording. We used its spectrogram frames as input to the classifiers.

\paragraph{Classification models.}
For classifiers using this preprocessing, the inputs were the log-mel spectrograms of the selected signals. We used ResNet-34\cite{He2015-vy} and ViT-S/32\cite{dosovitskiy2020image} for surface identification. We kept the native spectrogram size for ResNet-34 and resized the inputs to ViT-S/32 to $224\times224$. We initialized both backbones from pre-trained weights. Configurations using multiple signals combined independently extracted features through a Transformer layer\cite{Vaswani2017attention}. We also evaluated configurations that received the commanded speed and direction label as additional inputs. Figure~\ref{fig:classifier_architecture}b shows the audio and acceleration classifier with this optional input in Experiment II. We applied horizontal and vertical spectrogram flips and random erasing\cite{Zhong2020randomerasing} during training.

We trained the identification models with Adam\cite{Kingma2015adam} (learning rate $2.8\times10^{-4}$, batch size 256, mixed precision) for up to 800 epochs and stopped training when validation accuracy had not improved for 75 epochs. We refer to seed 42 as the reference seed. Unless otherwise stated, we report the mean and sample standard deviation of three training runs. In Experiment II, the three runs used seeds 42, 45 and 46. In Experiments III and IV, the seed determines the data split only, and model initialization and data sampling were not seeded. Supplementary Table~S3 reports the variation across three training runs. Unless otherwise stated, we report top-1 accuracy and express standard deviations in percentage points. The Supplementary Information reports additional checks and sensitivity analyses that are not required to follow the experiments below.

\FloatBarrier

\subsection*{Experiment I: Recording quality assessed by repeat agreement}

\label{sec:recording_quality}

\subsubsection*{Commanded trajectories and measured normal force}

To check whether the saved position commands reflected the specified recording conditions, we examined 800 strokes from 40 randomly sampled surfaces (repeat 0 at 0$^\circ$ and 90$^\circ$, five speeds and two target normal forces). We estimated speed by fitting a line to the position commands over the middle 50\% of each movement interval. The median ratio of estimated to commanded speed ranged from 0.9995 to 1.0009 across conditions. The commanded path lengths and starting bearings also agreed with the specified conditions. This check concerns the saved commands; the dataset contains no independent measurement of the executed motion.

\begin{figure}[!htbp]
    \centering
    \includegraphics[width=\linewidth]{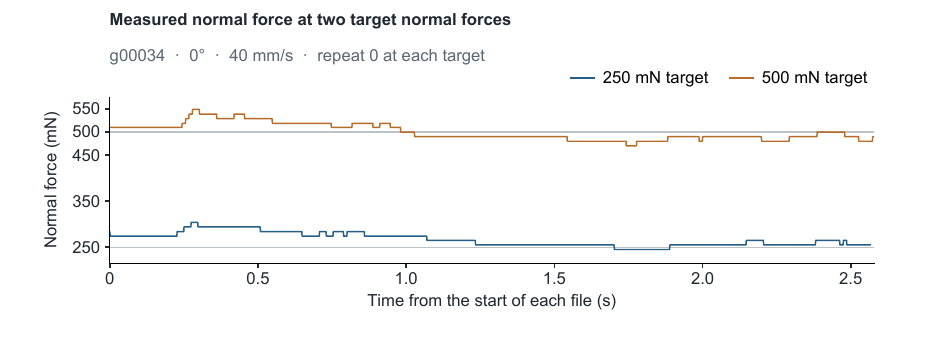}
    \caption{Measured normal force at the two targets. The traces come from two strokes on \texttt{g00034} at 0$^\circ$ and a commanded speed of 40\,mm/s, with repeat index 0 at each target (250 and 500\,mN). Light gray horizontal lines mark the target normal forces. Time is measured from the start of each record.}
    \label{fig:force_comparison}
\end{figure}

To compare measured and target normal forces, we calculated the mean force for each stroke using all saved rows. The medians of these per-stroke means were 280.9\,mN at the 250\,mN target (interquartile range 271.7--294.8\,mN) and 525.7\,mN at 500\,mN (514.9--548.6\,mN), each over 400 strokes. The median within-stroke population standard deviations were 18.5 and 23.1\,mN, respectively. At the 250\,mN target, median force across the different speeds ranged from 278.8 to 283.0\,mN. The example traces compare measured forces at the two targets on the same surface (Fig.~\ref{fig:force_comparison}).

The interquartile ranges did not overlap, and medians exceeded targets by 30.9 and 25.7\,mN.

\subsubsection*{Logging rates and recording durations}

In the same 800 strokes, acceleration and normal-force CSV timestamps agreed. We calculated the saved-row rate by dividing the number of CSV rows minus one by the recording duration. Its median was 8{,}590.5 rows/s (range 7{,}727--8{,}764) for acceleration and normal force and 95.62 rows/s (93.3--97.7) for commanded position. The saved normal-force value changed between consecutive rows at a median rate of 11.252 changes/s. Saved normal-force values were integer multiples of 9.8\,mN (1 gram-force). Saved acceleration values lay within $\pm4\,g$ on all three axes and reached that limit in 38 of the 800 strokes. Median recording durations of the processed audio were 4.74, 3.27, 2.52, 2.09 and 1.83\,s at commanded speeds of 20, 30, 40, 50 and 60\,mm/s, respectively. The medians for the other streams were within 0.05\,s of these values.

\subsubsection*{Audio processing and constant-value streams}

We compared audio power before and after processing using Welch power spectral densities (PSDs) from the main-microphone recordings and the processed audio. The comparison used a separate sample of 800 strokes from 40 surfaces selected at evenly spaced surface IDs. For each stroke, we calculated the main-minus-processed PSD difference in decibels for each frequency bin and took the median within each band. The median across strokes was 22.7\,dB at 20--$<1{,}000$\,Hz (interquartile range 22.6--22.7\,dB) and 2.3\,dB at 1--$<10$\,kHz. These differences describe how processing changed the recorded audio, which contains both frictional sound and background noise. They are close to the gains of a first-difference filter. In a further sample of 800 strokes from 40 surfaces, the correlation between the processed audio and the sample-to-sample difference of the main-microphone signal had a median of 0.993 (interquartile range 0.988--0.995). The processed audio is therefore close to a high-pass-filtered copy of the main channel, and the processing lowers frictional sound together with noise below about 1\,kHz.

To establish how often recorded values remained constant, we checked the acceleration and normal-force files. We retained and flagged 10{,}128 files with constant X and Z acceleration and 771 with constant force. The repeat-agreement analyses included these recordings.

\subsubsection*{Agreement between repeats without a classifier}

\paragraph{Repeatability of signal summary features.}
We assessed the stability of summary feature values across strokes repeated on the same measured surface under the same contact condition. For all 670{,}720 strokes, we used the log-mel spectrogram frames corresponding to the recorded interval to calculate the all-band and low-, middle- and high-band means in dB, the spectral centroid, and the temporal variation of the all-band mean. The low, middle and high bands comprised mel bins 0--42, 43--85 and 86--127, respectively. Temporal variation was the population standard deviation of the all-band dB mean across frames. For acceleration, we calculated aggregate features after averaging dB values across the three axes, and also calculated features for each axis.

For each frame, the spectral centroid is the mean of the mel-bin indices (0--127) weighted by relative power, obtained from each dB value $L$ as $10^{L/10}$. We averaged the framewise centroids over the frames corresponding to the recorded interval.

For each signal and feature, we grouped the values from the four repeats on the same measured surface under the same contact condition. We calculated the one-way random-effects intraclass correlation coefficient for a single measurement, ICC(1,1)\cite{Shrout1979icc}, over 167{,}680 groups, covering all combinations of 2{,}096 measured surfaces and 80 contact conditions.

The ICC is higher when variation among the four repeats within a group is smaller relative to variation between groups. Between-group variation includes differences in both measured surface and contact condition. With four repeats per group, we estimated the ICC as
\[
    \widehat{\mathrm{ICC}}(1,1)
    =\frac{MS_{\mathrm{between}}-MS_{\mathrm{within}}}
           {MS_{\mathrm{between}}+3MS_{\mathrm{within}}},
\]
where $MS_{\mathrm{between}}$ and $MS_{\mathrm{within}}$ are the between-group and within-group mean squares of a one-way analysis of variance of the feature values.

The ICCs for summary features of frictional sound and acceleration ranged from 0.75 to 0.96. For measured normal force, ICCs ranged from 0.74 to 0.82 for the all-band and low-, middle- and high-band dB means and for temporal variation. The mel-bin centroid had an ICC of 0.40. For the audio and acceleration features and for the dB means and temporal variation of measured normal force, variation within a surface--condition group was small relative to variation between groups. For the mel-bin centroid of measured normal force, within-group variation was larger relative to between-group variation, indicating lower repeat agreement than for the other features.

\paragraph{Time--frequency patterns in frictional sound.}
To assess whether frictional-sound patterns were more similar across matched repeats than across different surfaces or speeds, we took the central 43 frames (approximately one second) of each saved log-mel spectrogram. For each pair, we flattened the two spectrogram arrays in the same order and calculated Pearson correlation. We padded spectrograms shorter than 43 frames with zeros at the end and assigned a correlation of zero if either array had zero variance. Using the reference seed, we sampled 2{,}000 measured-surface--contact-condition groups without replacement. Within each group, we averaged correlations for all six pairs of the four repeats. For the different-surface and different-speed comparisons, we sampled one candidate for each comparison and compared repeat 0 with repeat 0. Mean correlations were 0.69 between repeats on the same surface under matched conditions, 0.61 between recordings of the same surface at different speeds, and 0.51 between recordings of different surfaces under matched conditions. In 97.4\% of the sampled groups, the mean correlation between repeats was higher than the correlation with the different surface. We repeated the comparison for the 27 groups of at least 20 surfaces that share a subcategory and a main shell fiber, sampling 2{,}000 measured-surface--contact-condition groups from these surfaces and drawing the comparison surface from a different garment. Mean correlation was 0.53 between different garments in the same group and 0.51 between garments that differed in both subcategory and main shell fiber, compared with 0.69 between repeats. The correlation between repeats was higher than the correlation with a different garment of the same group in 96.9\% of the sampled groups. Garments that share a subcategory and a main shell fiber therefore differed from one another almost as much as garments that share neither, and by more than the variability between repeats.

\FloatBarrier

\subsection*{Experiment II: Measured-surface identification}

\subsubsection*{Evaluation splits}

To test whether the recordings distinguish individual surfaces, we trained classifiers to identify the measured surface from a stroke that was not used in training. Every split included all 2{,}096 measured surfaces in both training and testing, and the classifiers predicted the measured-surface ID of each stroke from its recorded signals. For reference, if each of the 2{,}096 measured-surface IDs were predicted with equal probability, the expected accuracy would be approximately 0.05\% ($1/2{,}096$).

In held-out-condition splits, we withheld strokes recorded at a specified sliding speed, target normal force or direction across all measured surfaces. At test time, we predicted the measured-surface IDs from strokes recorded under the held-out condition.

Paired-direction holdout is a held-out-condition split in which both directions along the same sliding line are withheld from training. For example, when withholding 135$^\circ$ and 315$^\circ$, we trained on recordings from the other six directions and tested on recordings from the two held-out directions (Table~\ref{tab:split_strategies}). This evaluates whether surfaces included in training can be identified from recordings along a sliding line absent from training. All 167{,}680 recordings from the two held-out directions (2{,}096 measured surfaces $\times$ 80 strokes) formed the test set. We divided the 503{,}040 recordings from the remaining six directions at random, recording by recording, into 452{,}736 for training and 50{,}304 (10\%) for validation, using the reference seed. We used validation accuracy for early stopping and to select the evaluated weights.

\begin{table}[!htbp]
\centering
\caption{Recording splits for measured-surface identification. All splits include the same 2{,}096 surface IDs in training and testing. The random and repeat splits share contact conditions between training and testing. Each held-out-condition split excludes recordings at a specified speed, target normal force or pair of directions from training and uses recordings under that condition to identify the same surface IDs.}
\label{tab:split_strategies}
\scalebox{0.88}{\footnotesize
\begin{tabular}{@{}l >{\raggedright\arraybackslash}p{4.3cm} >{\raggedright\arraybackslash}p{3.6cm} >{\raggedright\arraybackslash}p{3.3cm}@{}}
\toprule
\textbf{Split} & \textbf{Assignment of recordings} & \textbf{Held out from training} & \textbf{What it measures} \\
\midrule
Random & All 80 contact conditions, with random stroke assignment (70/10/20) & No entire contact condition & Matched-condition baseline \\
Repeat & All 80 contact conditions, with repeats 0 and 1 for training, 2 for validation and 3 for testing & Repeat 2 (validation) and repeat 3 (testing) & Identification across repeats \\
Speed & All directions and target forces at 20--40\,mm/s for training and at 50\,mm/s for validation & 60\,mm/s & Identification at a held-out speed \\
Target normal force & All directions and speeds at a target of 250\,mN, with repeats 0--2 for training and repeat 3 for validation & 500\,mN target & Identification at a held-out target force \\
Direction & All speeds and target forces in the six remaining directions, with a random 10\% of these recordings for validation & Both directions of the 135$^\circ$/315$^\circ$ sliding line & Identification along a held-out sliding line \\
\bottomrule
\end{tabular}}
\end{table}

\FloatBarrier

\subsubsection*{Identification under matched and held-out contact conditions}

To establish baseline performance with contact conditions shared between training and testing, we used the random and held-out-repeat splits. Audio ResNet-34 accuracy was 99.0\% on the random split and 98.1\% on held-out repeats (Table~\ref{tab:split_modality_results}). The recordings therefore distinguish individual measured surfaces when the contact conditions are shared with training. Each measured surface was recorded in a single mounting, so this result does not separate differences between surfaces from differences between recording sessions. We also examined the 1{,}479 surfaces in the 27 groups that share a subcategory and a main shell fiber, using one trained model and 20 of the 80 contact conditions for each surface. The model assigned 98.0\% of their held-out repeats to the correct surface and 0.25\% to a different surface in the same group. It therefore seldom confused surfaces of garments of the same type and fiber with one another.

We compared identification under unseen contact conditions across the speed, target-force and paired-direction holdouts. For both backbones using audio, accuracy was lowest when the pair of directions was held out (Table~\ref{tab:split_modality_results}). Experiment III examines the direction holdouts further.

\begin{table}[!htb]
\centering
\caption{Measured-surface identification by input configuration and split. (a) ResNet-34. (b) ViT-S/32. Values are top-1 accuracies (\%), given as the mean $\pm$ standard deviation of three training runs. Motion inputs are the commanded speed and direction. The four bold values highlight the comparison of frictional sound alone with audio plus acceleration, both without motion inputs, when both 135$^\circ$ and 315$^\circ$ are excluded from training.}
\label{tab:split_modality_results}
\resizebox{\linewidth}{!}{
\begin{tabular}{@{}l *{6}{c} @{}}
\toprule
\multicolumn{7}{@{}l}{\textbf{(a) ResNet-34}} \\
\midrule
\textbf{Split} & \textbf{Audio} & \textbf{Audio+Motion} & \textbf{Audio+Accel.} & \textbf{Audio+Accel.+Motion} & \textbf{Accel.} & \textbf{Accel.+Motion} \\
\midrule
Random & 99.0 $\pm$ 0.0 & 99.8 $\pm$ 0.0 & 99.8 $\pm$ 0.0 & 99.8 $\pm$ 0.0 & 40.2 $\pm$ 0.3 & 50.0 $\pm$ 0.0 \\
Repeat & 98.1 $\pm$ 0.0 & 99.5 $\pm$ 0.1 & 99.5 $\pm$ 0.0 & 99.5 $\pm$ 0.0 & 35.5 $\pm$ 0.4 & 45.9 $\pm$ 0.4 \\
Speed & 93.2 $\pm$ 0.4 & 96.6 $\pm$ 0.6 & 93.8 $\pm$ 0.8 & 88.6 $\pm$ 2.2 & 8.4 $\pm$ 0.2 & 11.7 $\pm$ 0.9 \\
Force & 89.1 $\pm$ 0.1 & 95.5 $\pm$ 0.3 & 94.8 $\pm$ 0.7 & 95.1 $\pm$ 0.1 & 15.0 $\pm$ 0.0 & 19.8 $\pm$ 0.4 \\
Direction & \textbf{85.6 $\pm$ 0.5} & 86.1 $\pm$ 0.1 & \textbf{87.9 $\pm$ 0.5} & 87.5 $\pm$ 0.3 & 7.8 $\pm$ 0.2 & 7.6 $\pm$ 0.4 \\
\midrule
\addlinespace
\multicolumn{7}{@{}l}{\textbf{(b) ViT-S/32}} \\
\midrule
\textbf{Split} & \textbf{Audio} & \textbf{Audio+Motion} & \textbf{Audio+Accel.} & \textbf{Audio+Accel.+Motion} & \textbf{Accel.} & \textbf{Accel.+Motion} \\
\midrule
Random & 99.9 $\pm$ 0.0 & 99.8 $\pm$ 0.0 & 99.8 $\pm$ 0.0 & 99.8 $\pm$ 0.0 & 54.3 $\pm$ 0.9 & 54.1 $\pm$ 0.3 \\
Repeat & 99.7 $\pm$ 0.0 & 99.6 $\pm$ 0.1 & 99.6 $\pm$ 0.0 & 99.6 $\pm$ 0.0 & 49.2 $\pm$ 0.2 & 48.8 $\pm$ 0.6 \\
Speed & 98.7 $\pm$ 0.3 & 96.9 $\pm$ 0.5 & 96.8 $\pm$ 0.8 & 94.5 $\pm$ 1.2 & 11.3 $\pm$ 0.5 & 12.4 $\pm$ 0.5 \\
Force & 97.4 $\pm$ 0.2 & 96.9 $\pm$ 0.2 & 96.6 $\pm$ 0.2 & 96.2 $\pm$ 0.4 & 20.9 $\pm$ 0.2 & 21.1 $\pm$ 0.3 \\
Direction & \textbf{89.2 $\pm$ 0.2} & 86.6 $\pm$ 0.2 & \textbf{86.6 $\pm$ 1.7} & 86.8 $\pm$ 0.7 & 10.2 $\pm$ 0.3 & 9.7 $\pm$ 0.5 \\
\bottomrule
\end{tabular}
}
\end{table}

\subsubsection*{Signal fusion and additional motion inputs}

To assess whether acceleration affected identification accuracy, we compared frictional sound alone with frictional sound fused with acceleration (Table~\ref{tab:split_modality_results}). Acceleration alone gave lower accuracy than audio alone for both models on all condition holdouts. Without motion inputs, the paired-direction holdout gave ResNet-34 accuracies of 85.6\% for audio and 87.9\% for fusion, whereas ViT-S/32 accuracy decreased from 89.2\% to 86.6\%. The effects of fusion varied by model and split. To assess whether providing motion information affected accuracy, we compared audio-only inputs with audio supplemented by commanded speed and direction. With those inputs, ResNet-34 accuracy increased and ViT-S/32 accuracy decreased on all condition holdouts.

\FloatBarrier

\subsection*{Experiment III: Effect of the stroking motion}

In Experiment II, identification accuracy was lowest when a pair of directions was withheld (Table~\ref{tab:split_modality_results}). We therefore examined the effect of the stroking motion further in two ways: by withholding each direction and each pair of directions in turn, and by predicting the contact conditions from frictional sound on measured surfaces held out from training.

\subsubsection*{Surface identification with sliding directions withheld}

We extended the paired-direction holdout of Experiment II to all directions. We compared identification when a single direction was withheld with identification when both directions along the same sliding line were withheld. We evaluated all eight leave-one-direction-out folds, retaining the opposite direction in training, and all four leave-one-line-out folds, withholding both opposite directions. Across three training runs, mean audio ResNet-34 accuracies on the eight single-direction folds ranged from 92.7\% to 97.4\%, with a mean of 95.5\%. The two lowest values were 93.3 $\pm$ 0.0\% at 0$^\circ$ and 92.7 $\pm$ 0.1\% at 180$^\circ$. The four paired-line accuracies were 49.3 $\pm$ 0.4\% for 0$^\circ$/180$^\circ$, 86.2 $\pm$ 0.2\% for 45$^\circ$/225$^\circ$, 80.1 $\pm$ 0.2\% for 90$^\circ$/270$^\circ$ and 85.6 $\pm$ 0.5\% for 135$^\circ$/315$^\circ$ (the pair reported in Table~\ref{tab:split_modality_results}). The mean across the four pairs was 75.3\%. Identification therefore depended on the stroking motion: accuracy fell when both directions along a sliding line were absent from training.

For identification, the single-direction and paired-direction holdouts differ in whether recordings from the opposite direction are included in training, in the number of training directions (seven versus six) and in the test set (one direction versus two). Sliding directions are defined in the robot frame, and the same direction can make different angles with the fabric grain across measured surfaces. These comparisons therefore do not isolate the effect of sliding direction relative to the fabric grain.

\subsubsection*{Contact-condition prediction on held-out measured surfaces}

We assessed how accurately a classifier could predict sliding contact conditions from frictional sound on measured surfaces held out from training. Building on the evaluation of the Cluster Haptic Texture Dataset\cite{Eguchi2026texture_scidata}, we trained ResNet classifiers using the processed audio alone to predict five sliding speeds, eight sliding directions or two target normal-force levels. We trained the classifiers for 30 epochs using Adam, with the split defined by the reference seed. The target normal-force labels were the 250 and 500\,mN values in the filenames.

With the reference seed, we split the data by measured-surface ID into 1{,}467 training surfaces, 210 validation surfaces and 419 test surfaces. Checking the surface assignments against the garment IDs showed that 109 garments spanned more than one partition, including 71 shared by the training and test sets.

On measured surfaces held out from training, accuracy was 99.2 $\pm$ 0.1\% for sliding speed, 99.7 $\pm$ 0.1\% for sliding direction and 88.0 $\pm$ 0.7\% for target normal force across three surface splits. Predicting each class with equal probability would give 20.0\%, 12.5\% and 50.0\%. With a random split by stroke, the corresponding accuracies were 99.4 $\pm$ 0.0\%, 99.8 $\pm$ 0.1\% and 93.2 $\pm$ 0.3\%. The classifier thus predicted contact conditions on surfaces absent from training. Because the processed audio also contains sound from the moving apparatus, this result shows that the recordings carry information on the commanded motion but does not by itself attribute that information to frictional sound.

\subsection*{Experiment IV: Effect of training-set size on attribute prediction}

\subsubsection*{Prediction targets and measured-surface partition}

We used a shared ResNet backbone to predict five attributes from log-mel spectrograms of frictional sound on held-out measured surfaces. The target for main shell fiber had nine classes, the eight most frequent fibers and \emph{Other}. The garment category target had six classes: Tops, Skirts, Dresses, Pants, Jackets/Outerwear and \emph{Other}. The other three targets were binary: woven versus knitted, which side was measured, and whether the outer and inner materials differed. The fiber label is the main shell fiber, \texttt{fiber\_1}, and may differ from the composition of a measured lining. Woven versus knitted was a proxy label derived from the subcategory name. We labeled subcategory names containing \texttt{knit}, \texttt{sweater}, \texttt{jersey}, \texttt{cut-and-sew}, \texttt{rib}, \texttt{hoodie} or \texttt{cardigan} as knitted and the remaining names as woven.

We used the reference seed to assign measured-surface IDs to the training, validation and test sets, which contained 1{,}467, 209 and 420 measured surfaces, respectively. We refer to this assignment as the reference split. The 420 test IDs matched the test list in the dataset. At the garment level, 98 garments spanned more than one partition. For 56 of them, the split assigned different measured surfaces to training and testing. For example, it could assign the outer surface of a jacket to training and its lining to testing. The outer and inner surfaces can differ in material and surface properties. Because different surfaces of the same garment can occur in training and testing, the results of Experiment IV describe attribute prediction on measured surfaces held out from training.

We trained the model for 30 epochs with Adam, using a learning rate of $10^{-4}$ and a batch size of 32. We evaluated the checkpoint with the best validation performance on the test set. We excluded missing labels from the loss calculation and evaluation for each task. We evaluated the fiber task on the 413 measured surfaces with valid labels. For the audio+motion model, we passed the commanded direction (as its sine and cosine) and the commanded speed through a two-layer MLP and concatenated the output with the ResNet-34 features.

\subsubsection*{Overall accuracy and majority baselines}

For each task, the majority baseline is the accuracy obtained by assigning the most frequent class in the eligible test set to every surface in that set (Table~\ref{tab:attribute_accuracy_reference}). For main shell fiber, predicting polyester for all 413 eligible surfaces would yield 197 correct predictions, giving a majority baseline of 47.7\%. The model scores are computed over test strokes, with one randomly selected window per stroke. Every surface contributes 320 strokes, so the majority baselines are the same for strokes and for surfaces.

To compute class-balanced mean accuracy, we calculate accuracy separately for each true class and average the resulting values with equal weights. Always predicting polyester gives 100\% accuracy for polyester and 0\% for the other eight classes, yielding a mean of 11.1\% across the nine classes. For a binary task, always predicting the majority class gives 100\% for that class and 0\% for the other class, so the class-balanced majority baseline is 50\%.

\begin{table}[!htbp]
    \centering
    \small
    \caption{Attribute prediction on the reference split. Audio+Motion adds the commanded speed and direction as inputs. The Audio and Audio+Motion columns each give one training run. Majority is the accuracy obtained by always answering the most frequent class among the eligible test surfaces: 197 of 413 for main shell fiber, 219 of 420 for garment category, 271 of 419 for the woven/knitted proxy, 377 of 420 for measured side and 339 of 413 for outer/inner difference.}
    \label{tab:attribute_accuracy_reference}
    \setlength{\tabcolsep}{5pt}
    \begin{tabular}{@{}lrrrrrr@{}}
\toprule
 & \multicolumn{3}{c}{Overall accuracy (\%)} & \multicolumn{3}{c}{Class-balanced mean (\%)} \\
\cmidrule(lr){2-4}\cmidrule(lr){5-7}
Attribute & Audio & Audio+Motion & Majority & Audio & Audio+Motion & Majority \\
\midrule
Main shell fiber & 49.9 & 50.5 & 47.7 & 22.3 & 21.9 & 11.1 \\
Garment category & 53.3 & 54.3 & 52.1 & 32.3 & 29.1 & 16.7 \\
Woven/knitted proxy & 75.8 & 76.0 & 64.7 & 72.7 & 72.8 & 50.0 \\
Measured side & 88.9 & 89.8 & 89.8 & 63.7 & 59.9 & 50.0 \\
Outer/inner difference & 78.9 & 79.9 & 82.1 & 57.1 & 56.6 & 50.0 \\
\bottomrule
    \end{tabular}
\end{table}

In overall accuracy, the woven/knitted proxy showed the largest gain over the majority baseline. Predictions of main shell fiber and garment category slightly exceeded their baselines, while measured-side and outer/inner-difference prediction fell below them (Table~\ref{tab:attribute_accuracy_reference}). Adding the commanded speed and direction changed overall accuracy by at most 1.0 percentage point.

\subsubsection*{Per-class and per-surface performance}

With equal weighting across classes, the model exceeded the corresponding majority baseline on all five tasks (Table~\ref{tab:attribute_accuracy_reference}). Overall accuracy fell below the majority baseline for measured side and outer/inner difference. In both tasks, the model correctly classified some test examples from the less frequent class.

To examine variation across measured surfaces, we held the reference split fixed and evaluated the frictional-sound multitask ResNet-34 using random one-second windows in three training runs. For each measured surface, we averaged the accuracies from the three runs. Across the 413 surfaces with valid main shell fiber labels, the mean was 49.7\% and the median was 52.4\%. The class means were 70.0\% for 197 polyester surfaces and 12.0\% for 37 rayon surfaces. Accuracy was at most 5\% for 53 surfaces (12.8\%) and at least 95\% for 33 surfaces (8.0\%).

\subsubsection*{Effect of training-set size}

We examined how the number of training surfaces related to attribute prediction on measured surfaces held out from training. We used the reference split and two additional splits generated with seeds 43 and 44. We fixed the validation set and the 420-surface test set within each split. For each training-set size of 100, 250, 500, 1{,}000 or 1{,}467 surfaces, we drew a new sample from the pool of eligible training surfaces. We used the same model and training procedure, with one run per split and training-set size. Variation among the three runs at a given size includes differences in the data split, the training-surface sample and the training seed. In a separate check with the reference split and all 1{,}467 training surfaces fixed, the sample standard deviations across three training runs were 0.1--0.3 percentage points across the five tasks.

\begin{figure}[H]
    \centering
    \includegraphics[width=0.94\linewidth]{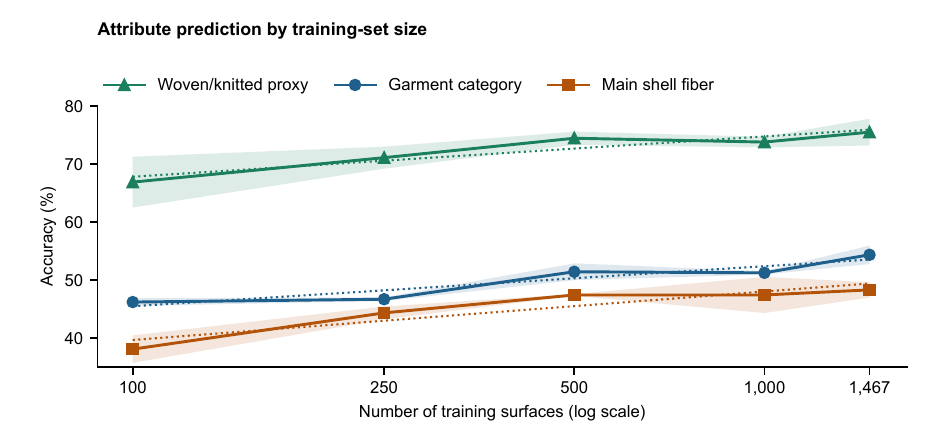}
    \caption{Training-set size and audio-based attribute accuracy (\%) on held-out measured surfaces. Each split used fixed validation and 420-surface test sets, with training surfaces sampled separately at each size. Points show the mean of one run from each of the three splits, shaded bands extend one sample standard deviation above and below the mean, and dotted lines show fits to the logarithm of the number of training surfaces. Woven versus knitted is a proxy label derived from the garment subcategory name.}
    \label{fig:scaling}
\end{figure}

Across the three splits, mean accuracy for garment category, main shell fiber and the woven/knitted proxy rose between 100 and 1{,}467 training surfaces. It increased from 46.2\% to 54.4\% for garment category (standard deviations of 0.7 and 1.6 percentage points), from 38.1\% to 48.3\% for main shell fiber (2.4 and 1.3 percentage points), and from 66.9\% to 75.5\% for the woven/knitted proxy (4.4 and 2.3 percentage points) (Fig.~\ref{fig:scaling}). Mean top-3 accuracy for main shell fiber across the three splits rose from 81.8\% to 88.1\%. Always answering polyester, cotton and rayon gives 85.2\% on the reference test set.

Between 500 and 1{,}000 training surfaces, mean accuracy decreased for garment category and the woven/knitted proxy and remained nearly unchanged for main shell fiber. Between 1{,}000 and 1{,}467 training surfaces, mean accuracy increased for these three tasks (Fig.~\ref{fig:scaling}). Within the evaluated range of 100--1{,}467 surfaces, fits of accuracy against the logarithm of training-set size indicated gains of 2.1--2.5 percentage points per doubling, depending on the task.

The smallest training-set size at which accuracy exceeded the test-set majority baseline in all three splits was 1{,}467 surfaces for garment category and 250 surfaces for the woven/knitted proxy. Accuracy for main shell fiber exceeded the baseline from 1{,}000 surfaces in the reference split and the split generated with seed 44. The accuracy for the split generated with seed 43 remained slightly below its baseline at 1{,}467 surfaces. Class-balanced accuracy exceeded the majority baseline on all five tasks (Table~\ref{tab:attribute_accuracy_reference}), which indicates that the recordings carry some information on product attributes. Overall accuracy for main shell fiber and garment category nevertheless remained close to the majority baselines, and accuracy did not increase monotonically with the number of training surfaces.

\FloatBarrier

\section*{Usage Notes}

\paragraph{Evaluation splits.}
To reproduce the reference split in Experiment IV, use the measured-surface ID lists in \protect\path{metadata/splits/}. Under this split, different measured surfaces of the same garment may be assigned to training and testing. To evaluate on held-out garments, assign all measured surfaces sharing the same \texttt{garment\_id} to a single partition. To identify known measured surfaces under matched contact conditions, split by repeat and keep all signals and input windows from the same stroke in a single partition. To evaluate under unseen contact conditions, withhold the corresponding recordings from training and from validation used for model selection. For an unseen sliding line, withhold both sliding directions along that line.

\paragraph{Inputs and preprocessing.}
The \texttt{audio/} directory contains the processed audio, which is close to a high-pass-filtered copy of the main-microphone channel (Experiment I). To study content below about 1\,kHz or to apply another noise-reduction method, start from the main and reference microphone recordings of the same stroke in \texttt{sound/}. In Experiment II, we computed log-mel spectrograms over the full recordings and randomly selected windows of approximately one second for both training and evaluation (Setup). Recording duration varies with commanded speed. The amount of zero padding used to bring recordings to a common length can therefore provide a cue to speed. When comparing results, state the window length, how the window positions were chosen and whether zero padding was applied.

\paragraph{Limitations of the records.}
Before analysis, consult \protect\path{metadata/known_anomalies.csv} to identify anomalies affecting the selected signals, and report the criteria used to exclude any recordings. Sliding directions are defined in instrument coordinates. A given direction can therefore correspond to different angles relative to the fabric grain across measured surfaces. Filenames give the target normal force, not the measured one; to compare applied normal forces, use the measurements in \texttt{force/}. The dataset contains no tangential-force measurements, so friction coefficients cannot be derived from it. \texttt{position/} holds commanded positions, not measured ones. Acceleration and force rows carry host arrival times and are not uniformly spaced, so resample them to a uniform rate before spectral analysis. Match signals by stroke and verify temporal alignment across streams for point-by-point comparisons. The attribute \texttt{fiber\_1} gives the main shell fiber, and the woven-versus-knitted label is a proxy derived from the subcategory name. To evaluate lining composition or actual fabric construction, verify these properties separately for the measured surface. The garments are second-hand, and the metadata do not describe their wear or laundering history.

\section*{Data Availability}
\label{sec:data_availability}
The ZOZO Garment Tactile Dataset is to be released in a public repository.

\section*{Code Availability}
\label{sec:code_availability}
The custom code used for audio processing and the validation experiments is to be released in a public repository.

\section*{Author Contributions}
T.K.\ planned and designed the measurement campaign and led its execution. T.K.\ also designed the machine learning validation experiments and evaluation procedures, carried out the validation, and wrote the initial draft.
M.E.\ constructed the measurement apparatus.
Y.H.\ revised the overall structure of the manuscript and edited the text throughout.
Y.H.\ and T.H.\ supervised the project and provided advice. 
All authors contributed to writing and approved the final manuscript.

\section*{Competing Interests}
At the time of the study, T.K. was employed by ZOZO NEXT, Inc., and Y.H. was employed by Cluster, Inc. M.E. was a student supervised by T.H. at the University of Tsukuba. The study was a collaboration between ZOZO, Inc. and Cluster, Inc. ZOZO, Inc. supplied the garment samples and arranged access to the measurement facilities.

\section*{Funding}
This work was supported by the JST Moonshot Research \& Development Program (Grant Number JPMJMS2013), JST ACT-X (Grant Number JPMJAX25C4) and JSPS KAKENHI (Grant Numbers JP25K00145, JP25H00722, JP22H01447, and JP23H04328), Japan.

\section*{Acknowledgements}
We thank Kota Yamagishi (ZOZO, Inc.)\ for arranging the garment samples and measurement facilities, and everyone who supported the measurement campaign, particularly the human-resources staff who recruited the measurement operators and the administrative staff at ZOZOBASE who arranged day-to-day measurement operations.
We also thank Style Factory Co., Ltd., who carried out the data collection. Finally, we are grateful to the Partner Desk team for supporting our research operations, and to our colleagues at ZOZO NEXT, Inc.\ for helpful discussions.
This work was supported by ABCI 3.0, which is provided by AIST and AIST Solutions.

\end{document}

%% file: tables_metadata_columns.tex
\begin{table}[!htbp]
\centering
\footnotesize
\caption{Columns of \texttt{garment\_metadata.csv}, which has 2{,}096 rows, one per measured surface.}
\label{tab:metadata_columns}
\begin{tabularx}{\linewidth}{@{}l l >{\raggedright\arraybackslash}X >{\raggedright\arraybackslash}p{2.4cm}@{}}
\toprule
\textbf{Column} & \textbf{Type} & \textbf{Values / description} & \textbf{Example} \\
\midrule
\texttt{surface\_id} & string & measured-surface ID; shared by all sensor and image file names & \texttt{g00001} \\
\texttt{garment\_id} & string & garment ID; measured surfaces of the same garment share the same value & \texttt{grp01291} \\
\texttt{brand} & string & brand name printed on the tag, with spelling variants unified & \texttt{J by blue} \\
\texttt{measured\_side} & categorical & measured side: \texttt{outer} or \texttt{inner} & \texttt{outer} \\
\texttt{outer\_inner\_material\_differs} & categorical & whether the outer and inner fabrics of the garment differ in material, recorded also when only one side was measured: \texttt{same} or \texttt{different} & \texttt{same} \\
\texttt{category} & categorical & garment category (11 values) & \texttt{Tops} \\
\texttt{subcategory} & categorical & garment type within the category (143 values) & \texttt{Knit / Sweater} \\
\texttt{fiber\_1} \dots \texttt{fiber\_5} & string & shell-fabric fiber names from the care label, in the order listed (up to five); the first is the main shell fiber & \texttt{Polyester}, \texttt{Nylon}, \texttt{Acrylic}, \texttt{Wool} \\
\texttt{ratio\_1\_pct} \dots \texttt{ratio\_5\_pct} & number & percentage of the corresponding fiber & \texttt{40}, \texttt{35}, \texttt{20}, \texttt{5} \\
\texttt{fiber\_6} & string & name of the sixth fiber, when the label lists more than five & \texttt{Polyurethane} \\
\bottomrule
\end{tabularx}
\end{table}